%% file: main.tex
\documentclass[letterpaper]{article}
\usepackage[table,dvipsnames]{xcolor}
\usepackage[T1]{fontenc}
\usepackage[preprint]{corl_2026}
\usepackage{times}
\usepackage{graphicx}
\usepackage{amsmath,amssymb}
\usepackage{booktabs}
\usepackage{multirow}
\usepackage{enumitem}
\usepackage{caption}

\newcommand{\bafr}{Base Action-Field Regularization}

\newcommand{\lossbc}{\mathcal{L}_{\mathrm{BC}}}
\newcommand{\lossreg}{\mathcal{L}_{\mathrm{reg}}}

\usepackage{tabularx,float,xspace}
\newcolumntype{Y}{>{\raggedright\arraybackslash}X}
\newcommand{\Sref}[1]{Sec.~\ref{#1}}
\newcommand{\Fref}[1]{Fig.~\ref{#1}}
\newcommand{\ie}{i.e.\@\xspace}

\input{project}
\hypersetup{pdftitle={When Fine-Tuning Drifts: Mitigating Policy Drift with Base Action-Field Regularization},pdfauthor={Wonjun Jo, Nam Hyeon-Woo, Yohan Park, Hyunwoo Ha, Tae-Hyun Oh},pdfsubject={Preprint}}

\title{When Fine-Tuning Drifts:
Mitigating Policy Drift with Base Action-Field Regularization}
\author{\small Wonjun Jo\textsuperscript{1}\quad Nam Hyeon-Woo\textsuperscript{1}\quad Yohan Park\textsuperscript{2}\quad Hyunwoo Ha\textsuperscript{1}\quad Tae-Hyun Oh\textsuperscript{2}\\[2pt]
\normalfont\small \textsuperscript{1}POSTECH\qquad \textsuperscript{2}KAIST}

\begin{document}
\maketitle
\vspace{-12pt}

\begin{center}
\includegraphics[width=1.0\linewidth]{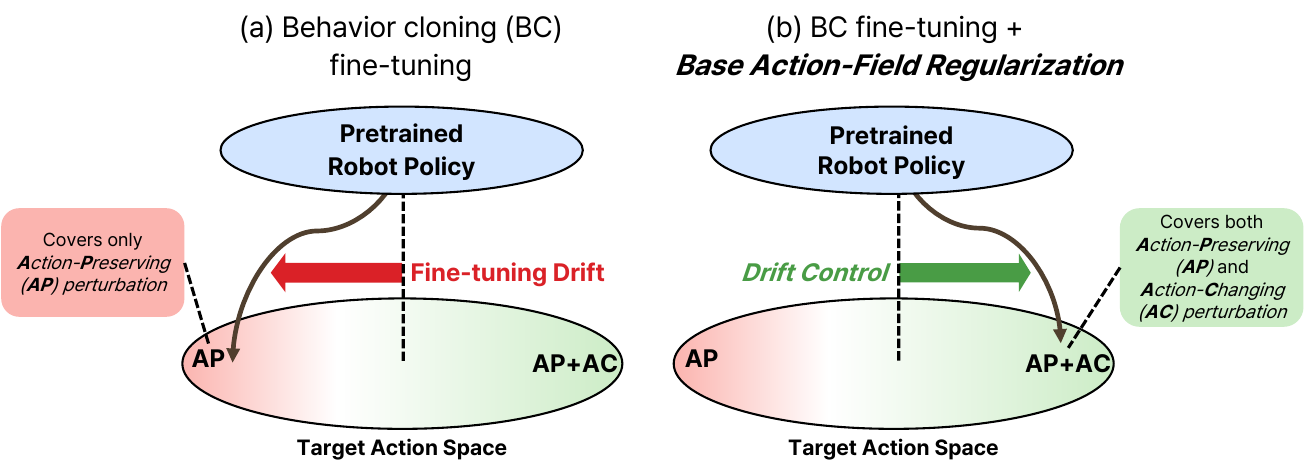}

\begin{minipage}{1.0\linewidth}
\captionsetup{
    type=figure,
    format=plain,
    margin=0pt,
    justification=raggedright,
    singlelinecheck=false
}
\caption{\textbf{Conceptual Illustration.}
(a) In few-demonstration behavioral cloning (BC) fine-tuning, the policy can overfit to demonstrated target actions~\citep{li2018l2sp,wortsman2022wiseft}, covering action-preserving (AP) cases where the pre-perturbation action remains sufficient while under-covering action-changing (AC) cases where a different action is required.
(b) Base Action-Field Regularization controls this drift by preserving the pretrained action prior during adaptation, leading to broader coverage of both AP and AC regions in the target action space.}
\label{fig:teaser}
\end{minipage}
\end{center}

\begin{abstract}
Generalist robot policies acquire broad visuomotor priors through pretraining. However, few-demonstration behavior cloning (BC) fine-tuning can overfit to demonstrated action patterns while still appearing successful on the original task distribution.
The resulting policy may appear successful when repeating demonstrated actions suffices, but becomes less robust when it should output a different action.
We refer to this phenomenon as \emph{fine-tuning drift}. To analyze fine-tuning drift, we introduce two quantitative diagnostics: \emph{Target Error}, which quantifies the mismatch between target and predicted actions, and \emph{Prior Drift}, which measures deviation from the pretrained action prior. We observe that Target Error and Prior Drift typically have a trade-off behavior,
yet a robustly adapted policy should achieve both low Target Error and low Prior Drift. Building on this insight, we propose Target Error--Prior Drift Pareto control to select a robustly adapted policy from candidates. Furthermore, we propose \emph{Base Action-Field Regularization} (BAFR) to incorporate this diagnosis in training. On the LIBERO-PRO benchmark, our method improves action-changing success rate from 26.12\% to 42.12\% while preserving action-preserving performance, improving the overall success rate from 65.70\% to 73.05\%. \ProjectPage
\end{abstract}

\section{Introduction}

Generalist robot policies are increasingly employed as reusable foundations for downstream manipulation tasks. Pretraining on diverse datasets enables the acquisition of broad visuomotor priors that are challenging to get from limited target data alone~\citep{brohan2022rt1,octo2024,black2025pi05}. Vision-language-action models (VLAs) additionally introduce language-conditioned semantic priors that facilitate instruction-following control~\citep{driess2023palme,brohan2023rt2,kim2024openvla,black2025pi05}. Given that collecting extensive robot demonstrations is both costly and time-consuming~\citep{mandlekar2023mimicgen}, such prior knowledge is particularly valuable in few-demonstration scenarios, as it provides a good initialization for subsequent adaptation.

In practice, adaptation is typically achieved through behavior cloning (BC) fine-tuning, which involves collecting demonstrations, fine-tuning the policy, and evaluating performance on in-distribution manipulation tasks~\citep{kim2024openvla,octo2024}. While this approach often shows effectiveness,
it can lead to overfitting the policy to demonstrated action patterns when data are limited~\citep{li2018l2sp,wortsman2022wiseft}. In such a case, the policy repeats the demonstrated action and succeeds when similar
actions are sufficient to solve a target task.
However, overfitting becomes particularly problematic when an adapted different action is required to deal with a slightly different task. For example, if the target position changes, the action should be changed accordingly.

We refer to this phenomenon as \emph{BC fine-tuning drift} because BC-only fine-tuning improves in-distribution performance but reduces generalizability (Figure~\ref{fig:teaser}(a)). To diagnose fine-tuning drift, we introduce two quantitative diagnostics: Target Error, which measures the mismatch between target demonstration actions and the model's predictions, and Prior Drift, which quantifies changes in action predictions relative to the initial pretrained policy.
We observe that Target Error and Prior Drift typically exhibit a trade-off behavior.
However, robust adaptation requires to achieve both low Target Error and low Prior Drift, so that the high generalizability is achieved.
These findings hint that robust adaptation should not focus solely on minimizing Target Error.

Based on these observations, we propose a simple principle for preserving useful pretrained priors after or during fine-tuning. Specifically, we introduce \textbf{Target Error--Prior Drift Pareto control} as a model selection strategy. This approach identifies checkpoints that achieve favorable trade-offs between Target Error and Prior Drift from a Pareto-style perspective. We also propose \textbf{Base Action-Field Regularization} (BAFR), a training-time regularizer that limits deviations from the pretrained action field to reduce unnecessary prior drift during adaptation (Figure~\ref{fig:teaser}(b)).

On LIBERO-PRO~\citep{liberopro2025} with $\pi_{0.5}$~\citep{black2025pi05}, Pareto drift control improves the action-changing success rate from 26.12\% to 35.88\%, and Base Action-Field Regularization further increases it to 42.12\%, while preserving action-preserving performance and improving the overall success rate from 65.70\% to 73.05\%. These results show that controlling fine-tuning drift is most beneficial for the tasks requiring for the policy to  change its action under task deviations, \ie, perturbation. We summarize our main contributions as follows:

\begin{itemize}[leftmargin=*]
    \item \textbf{Fine-Tuning Drift Diagnosis.} We diagnose fine-tuning drift with action-preserving/action-changing evaluation axes and Target Error--Prior Drift scores, showing that lower target error can coincide with larger prior drift and weaker action-changing robustness.
    \item \textbf{Target Error--Prior Drift Pareto Control.} We use a Pareto-style diagnostic plane and shortest normalized-distance rule to select robust checkpoints without perturbation rollouts.
    \item \textbf{Base Action-Field Regularization.} Guided by the diagnosis, we add a training-time action-field regularizer that controls Prior Drift and further improves action-changing robustness.
\end{itemize}

\section{Related Work}

\paragraph{Pretrained Robot Policy and Adaptation}
Pretrained robot policies are widely used as foundational models for robot adaptation. Research such as BC-Z~\citep{jang2022bcz} investigates zero-shot task generalization via language- and video-conditioned imitation. RT-1~\citep{brohan2022rt1} scales transformer-based policies using extensive real-world robot datasets, while RT-2~\citep{brohan2023rt2} incorporates web-pretrained vision-language models as vision-language-action (VLA) policies. Developments including Open X-Embodiment/RT-X~\citep{oneill2024openx}, OpenVLA~\citep{kim2024openvla,kim2025fine}, Octo~\citep{octo2024}, $\pi_{0}$~\citep{black2024pi_0}, and $\pi_{0.5}$~\citep{black2025pi05}, have further established large-scale robot policies as reusable foundations that can be adapted to downstream tasks with limited demonstrations.

Most adaptation approaches rely on behavior cloning (BC)~\citep{bain1995framework}, which is trained on expert state-action pairs. However, BC policies may exploit correlations that are predictive in the training data but not causally relevant to task success, a phenomenon referred to as causal confusion~\citep{dehaan2019causal}. This work investigates how fine-tuning a pretrained policy with a limited number of BC demonstrations can induce policy drift, thereby reducing the model's ability to generalize to scenarios requiring appropriate action adaptation.

\paragraph{Perturbation-Based Robustness Evaluation}
Models may fail when evaluated on challenging subpopulations or under distributional shifts~\citep{torralba2011datasetbias,sagawa2020groupdro}.
WILDS~\citep{koh2021wilds} formalizes the study of in-the-wild distribution shifts; shortcut learning~\citep{geirhos2020shortcut} demonstrates that models may exploit predictive but non-causal cues that do not generalize under shifted conditions. In the context of robotic manipulation, LIBERO-PRO~\citep{liberopro2025} introduces controlled perturbations to assess robustness beyond standard LIBERO~\citep{liu2023libero} success. This work investigates few-demonstration fine-tuning and control drift prior to preserve the pretrained prior of VLA.

\paragraph{Prior-Preserving Adaptation}
Preserving the pretrained prior during adaptation remains a significant challenge. Previous research has addressed this by constraining parameters~\citep{li2018l2sp,kirkpatrick2017ewc} or by aligning the behavior of earlier models~\citep{hinton2015distilling,li2016lwf,rusu2016policy}. An alternative strategy involves combining model parameters after fine-tuning~\citep{wortsman2022wiseft,wortsman2022modelsoups,ilharco2023taskarithmetic}. For VLA, RETAIN~\citep{retain2026} adopt parameter merging. This work introduces two strategies for model selection and regularization during training. In this work, we diagnoses action-field drift during fine-tuning and leverages this insight to guide Pareto drift control and fine-tuning regularization.

\section{Method}

In Sec.~\ref{sec:diagnostic_axes}, we describe two quantitative values to study behavior cloning. Then, we introduce the methods for the model selection (Sec.~\ref{sec:diagnosing_drift}) and the training (Sec.~\ref{sec:bafd}).

\subsection{Diagnostic Axes for Drift-Controlled Adaptation}
\label{sec:diagnostic_axes}

We view behavior cloning (BC) adaptation as balancing two competing effects: (1) fitting the target demonstrations, and (2) preserving the pretrained action-field. Let $\mathcal{D}=\{(o,a)\}$ denote the target demonstrations, where $o$ is an observation and $a$ is an expert action chunk. We adapt policy parameters $\theta$ from pretrained parameters $\theta_0$. While stronger fitting can improve matching to the target data, it may also induce larger deviation from the pretrained policy, potentially reducing robustness to states outside the target demonstration manifold. Conceptually, we characterize adaptation as:
\begin{equation}
\boxed{\text{Robust Policy Adaptation} \approx \textcolor{BrickRed}{\text{Target Fitting}} + \textcolor{NavyBlue}{\text{Prior Preservation}}}
\label{eq:adaptation_tradeoff}
\end{equation}

We define two diagnostic quantities to analyze adaptation behavior. We use a fixed diagnostic batch $\mathcal{B}_{\mathrm{diag}}$ from the LIBERO training data, with 8 samples for each of the 40 tasks. First, we define \textcolor{BrickRed}{Target Error} $T(\theta)$ as the BC objective evaluated on $\mathcal{B}_{\mathrm{diag}}$, measuring how well the adapted policy fits the target demonstrations. Second, we define \textcolor{NavyBlue}{Prior Drift} $D(\theta)$ as the deviation between the adapted policy and the frozen pretrained policy given the same inputs, measuring how far the adapted policy moves from the pretrained action prior
during adaptation.

\paragraph{Standard behavior cloning}
In standard BC~\citep{bain1995framework}, the policy regresses expert actions from observations using an $\ell_2$ objective. Accordingly, \textcolor{BrickRed}{Target Error} corresponds to the BC loss on the diagnostic batch, while \textcolor{NavyBlue}{Prior Drift} measures the deviation from the frozen pretrained policy:
\begin{equation}
\begin{aligned}
T(\theta) &= \mathbb{E}_{(o,a)\sim\mathcal{B}_{\mathrm{diag}}} \left[ \|\pi_\theta(o)-a\|_2^2 \right], \qquad
D(\theta) = \mathbb{E}_{(o,a)\sim\mathcal{B}_{\mathrm{diag}}} \left[ \|\pi_\theta(o)-\pi_{\theta_0}(o)\|_2^2 \right].
\end{aligned}
\end{equation}

\paragraph{Flow-matching behavior cloning}
Flow-matching formulations~\cite{lipman2022flow, liu2022rectified} have been widely adopted for robot policy learning~\cite{black2024pi_0,black2025pi05}.
Instead of directly regressing actions, the policy learns a velocity (action) field over noisy action states and diffusion time steps.
Given Gaussian noise $\epsilon\sim\mathcal{N}(0,I)$ and interpolation time $t\in(0,1)$, the noisy action state and target velocity are defined as
\begin{equation}
    x_t = t\epsilon + (1-t)a,
    \qquad
    u_t = \epsilon-a.
\end{equation}

The flow-matching policy $v_\theta(o,x_t,t)$ is trained to predict the target velocity.
Accordingly, \textcolor{BrickRed}{Target Error} corresponds to the flow-matching objective evaluated on the diagnostic batch, while \textcolor{NavyBlue}{Prior Drift} measures the deviation from the frozen pretrained velocity field:
\begin{equation}
\resizebox{0.9\linewidth}{!}{$
\begin{aligned}
T(\theta) &= \mathbb{E}_{\mathcal{B}_{\mathrm{diag}},\epsilon,t} \left[ \|v_\theta(o,x_t,t)-u_t\|_2^2 \right], \qquad
D(\theta) = \mathbb{E}_{\mathcal{B}_{\mathrm{diag}},\epsilon,t} \left[ \|v_\theta(o,x_t,t)-v_{\theta_0}(o,x_t,t)\|_2^2 \right].
\end{aligned}
$}
\end{equation}

\paragraph{Diagnostic use}
\textcolor{BrickRed}{Target Error} and \textcolor{NavyBlue}{Prior Drift} provide a two-dimensional view of adaptation. Low \textcolor{BrickRed}{Target Error} indicates strong target fitting, whereas low \textcolor{NavyBlue}{Prior Drift} indicates preservation of the pretrained action-field. Robust policy adaptation should balance both, corresponding to candidates near the lower-left region of the Target Error--Prior Drift plane. We use this plane to diagnose fine-tuning drift, select Pareto-controlled checkpoints, and motivate the regularization of \textcolor{NavyBlue}{Prior Drift}.

\begin{figure}[!t]
\centering
\includegraphics[width=1.0\linewidth]{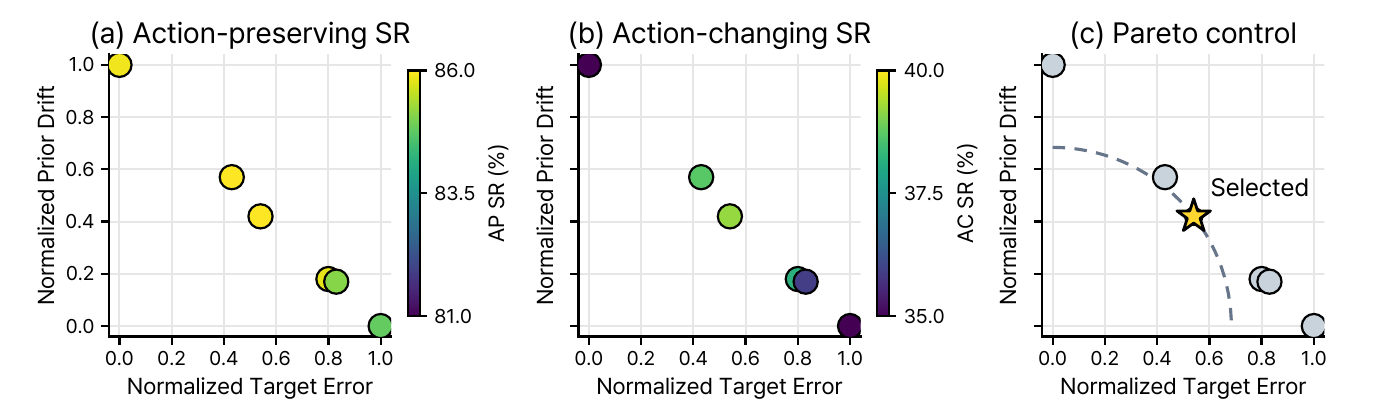}
\caption{\textbf{Candidate selection on the normalized Target Error--Prior Drift plane.}
AP and AC denote action-preserving and action-changing perturbations.
We plot candidate policies as circles by varying batch size and training steps, using the same subset of candidates across (a--c).
Target Error and Prior Drift show an inverse trade-off: AP success rate (SR) remains consistently high across most candidate policies,  while AC SR peaks near a balanced point.
The selected candidate in (c) is the first point reached by expanding a dashed circle from the lower-left corner.}
\label{fig:pareto}
\end{figure}

\subsection{Diagnosing and Controlling Fine-Tuning Drift}
\label{sec:diagnosing_drift}

We categorize perturbation scenarios by whether the original action remains same. \textbf{Action-Preserving (AP)} perturbations preserve the required action, such as changing object appearance or rephrasing the instruction while the same manipulation remains correct. \textbf{Action-Changing (AC)} perturbations require action changes, such as swapping the target object or changing the goal relation. In LIBERO-PRO~\citep{liberopro2025}, appearance/language perturbations are AP, while swap/task perturbations are AC.

We next empirically examine the relationship between the two diagnostic quantities introduced in Eq.~\ref{eq:adaptation_tradeoff}. Based on the interpretation above, we expect \textcolor{BrickRed}{Target Error} and \textcolor{NavyBlue}{Prior Drift} to exhibit a trade-off relationship during adaptation. To verify this tendency, we fine-tune policies under diverse training configurations by varying the batch size and training steps.

Figure~\ref{fig:pareto} visualizes the resulting candidate policies using normalized \textcolor{BrickRed}{Target Error} on the x-axis and normalized \textcolor{NavyBlue}{Prior Drift} on the y-axis. We observe three key trends:

\begin{itemize}[leftmargin=*,itemsep=2pt,topsep=2pt]
\item Figures~\ref{fig:pareto}(a,b) show a clear inverse relationship between \textcolor{BrickRed}{Target Error} and \textcolor{NavyBlue}{Prior Drift}.

\item As shown in Fig.~\ref{fig:pareto}(a), AP success remains consistently high across most candidate policies, indicating that same-action cases are already stable.

\item In contrast, Figure~\ref{fig:pareto}(b) shows that AC success peaks near an intermediate trade-off region, suggesting that successful action adaptation requires both sufficient target fitting and preservation of the pretrained action-field.
\end{itemize}

These results suggest that minimizing target fitting error alone is insufficient for robust adaptation.
Even for the tasks where action is required to be changed for solving task,
the adapted policy must also preserve enough of the pretrained action-field.

\paragraph{Target Error--Prior Drift Pareto control}
When multiple fine-tuned policies are trained under varying configurations, a key challenge is to select a robustly adapted policy without depending
on perturbation-based rollout evaluation. Minimizing only Target Error or only Prior Drift does not ensure optimal robustness to action changes. Robust adaptation is typically achieved near the Pareto-optimal trade-off region between target fitting and prior preservation.

Building on this observation, policies are selected using the Target Error--Prior Drift Pareto frontier. Let $\mathcal{A}$ represent the set of candidate policies, each evaluated using the two diagnostic quantities prior to perturbation rollout evaluation. We normalize $T$ and $D$ across $\mathcal{A}$ to obtain $\widehat{T}$ and $\widehat{D}$. With normalized scores $\widehat{T}(\theta)$ and $\widehat{D}(\theta)$, a balanced candidate is chosen such that both diagnostic quantities are jointly minimized:

\begin{equation} r(\theta_i)= \sqrt{\widehat{T}(\theta_i)^2+\widehat{D}(\theta_i)^2}, \qquad \theta^*=\arg\min_{\theta_i\in\mathcal{A}} r(\theta_i). \end{equation}

This selection rule identifies a point on the Pareto frontier where target fitting and prior preservation are jointly balanced. Notably, the selection process depends exclusively on the proposed diagnostic quantities and does not incorporate perturbation rollout success labels.

\begin{figure}[t] \centering \includegraphics[width=\linewidth]{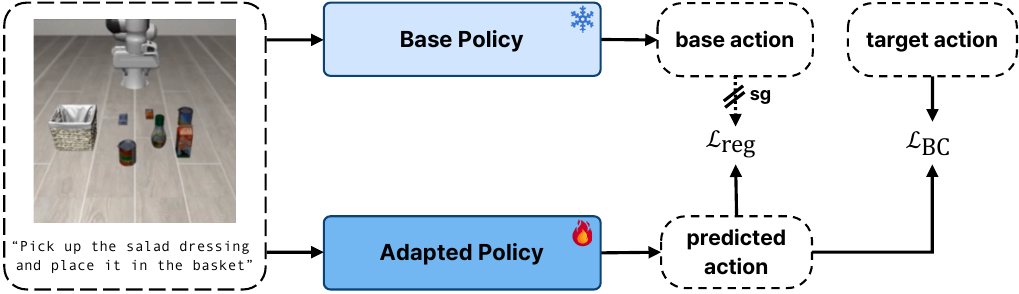} \caption{\textbf{Base Action-Field Regularization.} The adapted policy is trained with BC supervision, while a frozen base policy provides a stop-gradient action-field reference. The regularization term limits drift from the pretrained action-field during fine-tuning.} \label{fig:method_pipeline} \end{figure}

\subsection{Base Action-Field Regularization}
\label{sec:bafd}

The preceding Pareto-based policy selection shows that robust adaptation should control both \textcolor{BrickRed}{Target Error} and \textcolor{NavyBlue}{Prior Drift}. Rather than only selecting among already fine-tuned candidates, we add the prior-drift control to the training objective. Candidate selection can require multiple training runs, while training-time regularization can encourage a similar balance within training procedure.

We express this goal as fitting the target demonstrations while limiting excessive drift from the pretrained action-field:
\begin{equation}
\min_\theta \quad T(\theta) \qquad \text{subject to} \qquad D(\theta)\le \delta,
\end{equation}
Relaxing this constraint gives the following regularized objective:
\begin{equation}
\min_\theta \quad T(\theta) + \lambda D(\theta),
\end{equation}
where $\delta$ is the drift threshold and $\lambda \ge 0$ balances target fitting and prior preservation.

In standard behavior cloning, these two terms correspond to
\begin{equation}
T(\theta) \approx \lossbc(\theta), \qquad D(\theta) \approx \lossreg(\theta,\theta_0),
\end{equation}
where
\begin{equation}
\lossreg(\theta,\theta_0) = \mathbb{E}_{(o,a)\sim\mathcal{D}} \left[ \left\| \pi_\theta(o) - \mathrm{sg}\left(\pi_{\theta_0}(o)\right) \right\|_2^2 \right].
\end{equation}
Similarly, in flow-matching behavior cloning, the prior-preservation term is given by
\begin{equation}
\lossreg(\theta,\theta_0) = \mathbb{E}_{(o,a)\sim\mathcal{D},\epsilon,t} \left[ \left\| v_\theta(o,x_t,t) - \mathrm{sg}\left(v_{\theta_0}(o,x_t,t)\right) \right\|_2^2 \right],
\end{equation}
where $\mathrm{sg}(\cdot)$ indicates that gradients are stopped through the pretrained policy. The resulting practical training objective is
\begin{equation}
\mathcal{L}(\theta) = \lossbc(\theta) + \lambda_{\mathrm{act}} \lossreg(\theta,\theta_0),
\end{equation}
where $\lambda_{\mathrm{act}}$ is the regularization coefficient.
This objective fits the target demonstrations while limiting excessive drift from the pretrained action-field during adaptation.

\section{Experiments}

We first describe the experimental setup (Sec.~\ref{sec:exp_setup}), then report results on original and perturbed scenarios (Sec.~\ref{sec:exp_robustness}). We analyze the proposed method (Sec.~\ref{sec:exp_analysis}), report a real-robot evaluation (Sec.~\ref{sec:real}), and compare checkpoint selection rules and regularizers (Sec.~\ref{sec:additional}).

\subsection{Experimental Setup}
\label{sec:exp_setup}

\paragraph{Models}
We use $\pi_{0.5}$~\citep{black2025pi05} as our primary backbone and additionally evaluate OpenVLA-OFT~\citep{kim2025fine}. All models are initialized from the official checkpoints released by the corresponding repositories.

\paragraph{Benchmarks}
We fine-tune on target demonstrations from LIBERO~\citep{liu2023libero} and evaluate robustness on LIBERO-PRO~\citep{liberopro2025}. We report original LIBERO success and four perturbation axes: object perturbations modify object appearance, language perturbations rephrase the instruction, swap perturbations change the target object, and task perturbations alter the goal relation or required manipulation. Object and language perturbations are treated as action-preserving because the correct behavior can remain the same, while swap and task perturbations are action-changing because the policy should change its action when the target object, goal relation, or required manipulation changes. We use rollout success rate as the metric, following the official LIBERO-PRO evaluation protocol.

\paragraph{Implementation details}
For Pareto drift control, candidates are generated by varying standard fine-tuning hyperparameters such as batch size and training steps, and the candidate closest to the origin in the normalized Target Error--Prior Drift plane is selected using diagnostic scores only. In our primary $\pi_{0.5}$ setting, this selects a batch size of 64 and the 25k-step checkpoint. For Base Action-Field Regularization, we start a separate fine-tuning run from the same pretrained initialization and select the regularization coefficient $\lambda_{\mathrm{act}}$ using the same Pareto diagnostic criterion.

\subsection{Action-Preserving and Action-Changing Robustness}
\label{sec:exp_robustness}

\paragraph{Drift-control effectiveness}
We evaluate whether controlling fine-tuning drift improves success rates under original and perturbed LIBERO-PRO scenarios. Table~\ref{tab:main} reports performance on original tasks, action-preserving perturbations, and action-changing perturbations. The $\pi_{0.5}$ maintains high action-preserving success, with an AP average of 91.50\%, but drops substantially on action-changing perturbations, with an AC average of 26.12\%. Pareto drift control improves the AC average to 35.88\%, and Base Action-Field Regularization further raises it to 42.12\%, while preserving the AP average at 91.50\%. The overall average also increases from 65.70\% to 73.05\%. This result suggests that training-time Prior Drift control complements diagnostic candidate selection. Overall, the gains are concentrated on action-changing perturbations, supporting our claim that fine-tuning drift is most harmful when the policy must modify its action.

\begin{table}[t]
\centering
\small
\caption{\textbf{Rollout success rate (\%) on LIBERO and LIBERO-PRO.} Object and language perturbations are action-preserving, while swap and task perturbations are action-changing. AP Avg. averages object and language success; AC Avg. averages swap and task success; All Avg. averages original success and all perturbation axes.}
\label{tab:main}
\begin{tabular}{lcccccccc}
\toprule
\multirow{2}{*}{Method} & \multirow{2}{*}{Orig} & \multicolumn{3}{c}{Action Preserving}  & \multicolumn{3}{c}{Action Changing}  & \multirow{2}{*}{All Avg.} \\ \cmidrule(lr){3-5} \cmidrule(lr){6-8}
&  & Obj & Lang & Avg. & Swap & Task & Avg. & \\
\midrule
$\pi_{0.5}$
& 93.25 & \textbf{86.25} & 96.75 & \textbf{91.50} & 27.00 & 25.25 & 26.12 & 65.70 \\
+ Pareto drift control
& 95.50 & 81.00 & 97.00 & 89.00 & 40.00 & 31.75 & 35.88 & 69.05 \\
+ Base Action-Field Reg.
& \textbf{98.00} & 84.75 & \textbf{98.25} & \textbf{91.50} & \textbf{44.75} & \textbf{39.50} & \textbf{42.12} & \textbf{73.05} \\
\bottomrule
\end{tabular}
\end{table}

\paragraph{Comparison with recent robustness strategies}
We next compare with related robustness strategies that intervene at different stages of the policy. Vision-Language Steering (VLS)~\citep{liu2026vls} modifies a frozen policy at test time, while RETAIN~\citep{retain2026} performs post-hoc parameter merging between the pretrained checkpoint and the fine-tuned checkpoint. For RETAIN, we report the best $\alpha$ selected by the average success over swap and task perturbations. Even with this favorable selection, RETAIN yields only a marginal improvement over the $\pi_{0.5}$ on action-changing perturbations. In contrast, drift-controlled fine-tuning substantially improves the average success on the same axes, with the full method reaching 42.12\%. These results suggest that directly controlling action-field drift during adaptation provides a strong robustness strategy for action-changing perturbations.

\begin{table}[t]
\centering
\small
\caption{\textbf{Comparison with related robustness strategies in success rate (\%).} The table provides a compact comparison on action-changing axes; methods differ in intervention stage. RETAIN merges the pretrained and fine-tuned checkpoints, and we report the best $\alpha$ selected by average success on these two perturbation axes.}
\label{tab:related_robustness}
\begin{tabular}{llccc}
\toprule
Method & Strategy & Swap pert. & Task pert. & Avg. SR \\
\midrule
$\pi_{0.5}$ & None & 27.00 & 25.25 & 26.12 \\
+ VLS (arXiv'26)~\citep{liu2026vls} & Test-time steering & 35.13 & 38.50 & 36.82 \\
Best RETAIN (ICLR'26, $\alpha=0.9$)~\citep{retain2026} & Weight interpolation & 29.30 & 25.10 & 27.20 \\
\midrule
+ Pareto drift control & Pareto selection & 40.00 & 31.75 & 35.88 \\
+ Base Action-Field Reg. & Regularized fine-tuning & \textbf{44.75} & \textbf{39.50} & \textbf{42.12} \\
\bottomrule
\end{tabular}
\end{table}

\noindent
\begin{minipage}[t]{0.58\linewidth}
\vspace{0pt}
\paragraph{Backbone generalization}
To examine whether drift control is specific to $\pi_{0.5}$, we further apply our method to OpenVLA-OFT~\citep{kim2025fine}. Table~\ref{tab:openvla_oft} reports an additional backbone check on task perturbations, which require action changes under perturbation. Improvement with our method provides initial evidence that the proposed drift-control principle transfers beyond the primary backbone. OpenVLA-OFT details are provided in the supplement.
\end{minipage}
\hfill
\begin{minipage}[t]{0.40\linewidth}
\vspace{0pt}
\centering
\small
\captionsetup{type=table}
\captionof{table}{\textbf{OpenVLA-OFT task-perturbation success rate (\%).}}
\label{tab:openvla_oft}
\vspace{-0.04in}
\begin{tabular}{lc}
\toprule
Method & Task Pert. \\
\midrule
OpenVLA-OFT~\citep{kim2025fine} & 9.25 \\
+ Ours & \textbf{19.30} \\
\bottomrule
\end{tabular}
\end{minipage}

\subsection{Qualitative Analysis}
\label{sec:exp_analysis}

\begin{figure}[!t]
\centering
\includegraphics[width=1.0\linewidth]{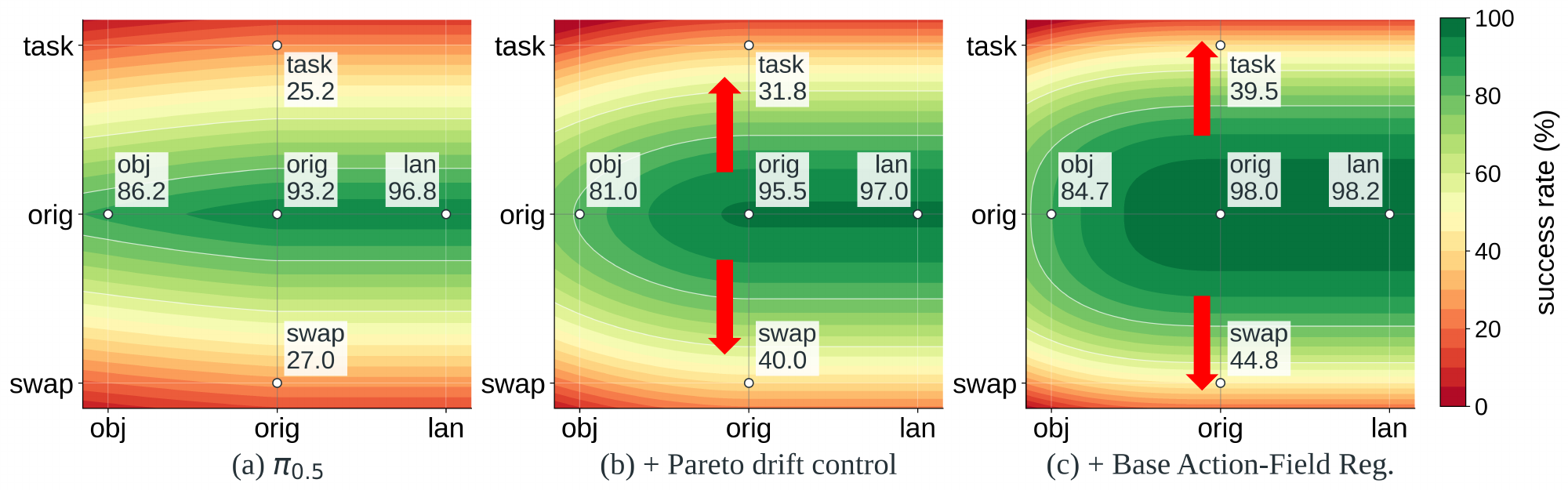}
\caption{\textbf{Action-perturbation performance landscapes.} We visualize interpolated landscapes over action-preserving and action-changing perturbation coordinates for $\pi_{0.5}$, Pareto drift control, and Base Action-Field Regularization. From left to right, the high-success region expands, especially along the action-changing axis, consistent with improved robustness under swap and task perturbations.}
\label{fig:coverage}
\vspace{-5mm}
\end{figure}

\paragraph{Perturbation landscapes}
We first provide a qualitative view of how drift control influences performance across the perturbation space. Figure~\ref{fig:coverage} presents an interpolated success-rate landscape over action-preserving and action-changing perturbation coordinates. As the approach transitions from $\pi_{0.5}$ to Pareto drift control and subsequently to Base Action-Field Regularization, the high-success region expands, particularly along the action-changing axis, as indicated by the red arrow in \Fref{fig:coverage}. This pattern aligns with the rollout results in Table~\ref{tab:main}. Furthermore, this finding supports the intuition depicted in Figure~\ref{fig:teaser}: drift control improves performance under perturbations.

\begin{figure}[t]
\centering
\includegraphics[width=1.0\linewidth]{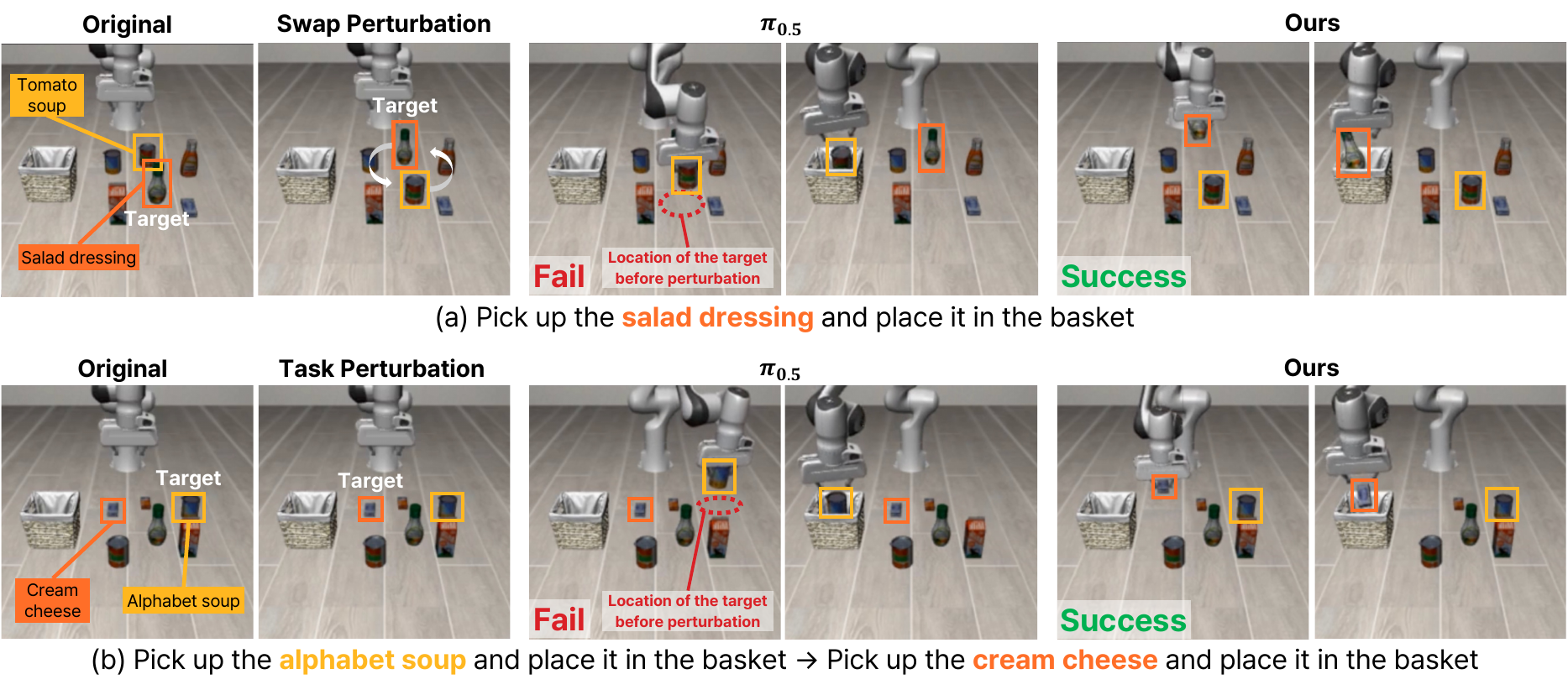}
\caption{\textbf{Action retargeting under action-changing perturbations.} We compare $\pi_{0.5}$ with our drift-controlled policy. While $\pi_{0.5}$ often repeats the pre-perturbation action pattern, our policy adapts more consistently to the perturbed target and completes the manipulation.}
\label{fig:qual}
\vspace{-5mm}
\end{figure}

\paragraph{Action retargeting examples}
We next inspect rollout examples on action-changing perturbations. Figure~\ref{fig:qual} shows that $\pi_{0.5}$ often continues to follow the action pattern associated with the pre-perturbation setting even after the target object or goal relation changes. In contrast, our drift-controlled policy does not simply repeat the original behavior, but adjusts its action to the perturbed target and successfully completes the manipulation. These examples illustrate the behavior difference behind the quantitative gains in swap and task success.

\newpage
\input{real}
\input{additional}
\section{Limitations}
Our diagnostic scores are not a substitute for rollout evaluation and do not certify OOD robustness. They are used to select adaptation candidates before LIBERO-PRO evaluation, while final claims are still based on rollout success. Our main experiments focus on simulation benchmarks with $\pi_{0.5}$, with OpenVLA-OFT included as an additional backbone. This controlled setting allows us to isolate fine-tuning drift and evaluate action-preserving versus action-changing robustness under consistent perturbation protocols. Extending the diagnostic to broader task families and perturbation types would further clarify when prior-drift control is most useful. Broader validation across more generalist policies remains an important direction for future work.

\section{Conclusion}
We study the adaptation of generalist robot policies using few target demonstrations. We introduce two diagnostics: Target Error, which quantifies agreement with target demonstrations, and Prior Drift, which assesses deviation from the pre-trained policy prior. The analysis demonstrates a consistent trade-off between these metrics, as reducing Target Error frequently increases Prior Drift. This finding indicates that adaptation may overfit to target demonstration performance while diminishing behaviors essential for generalization. To address this challenge, two methods for controlling policy drift are proposed: Target Error--Prior Drift Pareto Control, a model selection strategy that identifies checkpoints with both low target error and low prior drift, and Base Action-Field Regularization, a training-time objective that preserves the pre-trained action prior during adaptation. Evaluations on LIBERO-PRO show that both methods consistently enhance robustness and generalization compared to existing baselines. These findings indicate that effective adaptation requires not only fitting target demonstrations but also maintaining the prior from the pre-trained VLA, and that explicitly measuring and controlling policy drift offers a practical approach to achieving more reliable robot adaptation.

\newpage

\input{main.bbl}
\clearpage
\input{supple}
\end{document}

%% file: project.tex
\definecolor{projectlink}{rgb}{.784,.003,.313}
\def\ProjectURL{https://bafr-robot.github.io/}
\newcommand{\ProjectPage}{\href{\ProjectURL}{\textcolor{projectlink}{\mbox{Project page}}}}

%% file: real.tex
\subsection{Real-Robot Evaluation}
\label{sec:real}
We test whether a fine-tuned policy generalizes to a new object position on a real robot. Using ten box pickup demonstrations on a Franka FR3, we fine-tune $\pi_{0.5}$ with BC for 5k and 20k steps in independent runs without BAFR. When we shift the box forward by one box length (Fig.~\ref{fig:robot}), only the 5k-step policy succeeds (6/10 trials).
This result suggests that our approach to controlling policy drift may also apply to real robots.

\begin{center}
\begin{minipage}{\linewidth}\centering
\setlength{\unitlength}{\dimexpr\linewidth/1063\relax}
\begin{picture}(1063,210)
\put(0,0){\includegraphics[width=\linewidth]{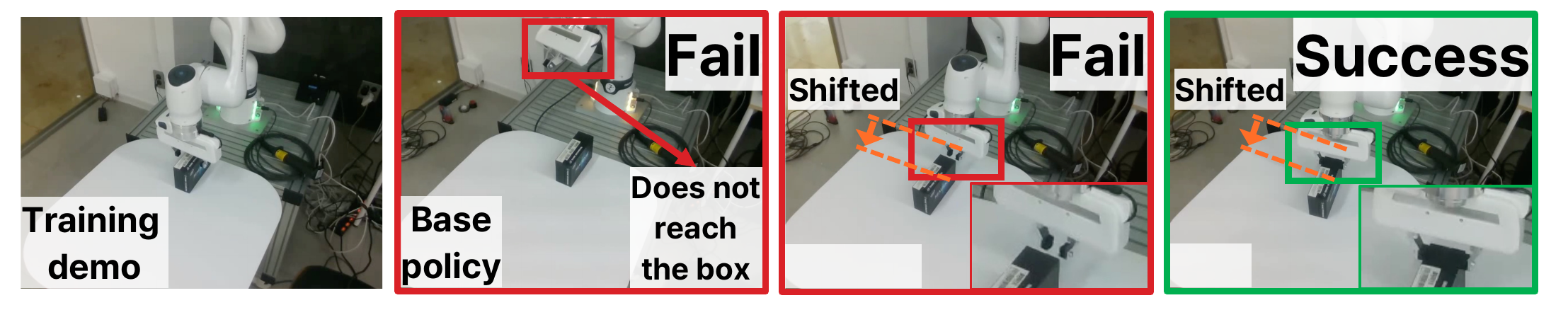}}
\setlength{\fboxsep}{0pt}
\put(533,14){\colorbox{white}{\makebox(122,34){\small\bfseries BC 20k}}}
\put(792,14){\colorbox{white}{\makebox(115,34){\small\bfseries BC 5k}}}
\end{picture}
\captionof{figure}{\textbf{Real-robot box pickup.} When the box is shifted forward by one box length from its demonstrated position (left), BC 5k generalizes better (6/10 successes) than BC 20k and the base policy (0/10 each).}\label{fig:robot}
\end{minipage}
\end{center}

%% file: additional.tex
\par
\subsection{Checkpoint Selection and Regularization}
\label{sec:additional}

We investigate whether incorporating Prior Drift improves checkpoint selection over validation loss alone and whether regularizing the action field is more effective than regularizing \mbox{model parameters}~(Table~\ref{tab:additional}).

\paragraph{Checkpoint selection}
The validation baseline evaluates the BC training objective on held-out demonstrations. It measures target fit alone and selects the 30k checkpoint with the lowest validation loss (32.63\% AC success). Pareto drift control balances Target Error and Prior Drift and selects the 25k checkpoint, which achieves 35.88\% AC success.
Prior Drift can thus help identify robust checkpoints that validation loss alone misses.

\paragraph{Regularization}
We compare BAFR with two standard parameter regularizers. Weight decay shrinks weights toward zero, while $L_2$-SP~\citep{li2018l2sp} penalizes deviations from the pretrained weights. By contrast, BAFR penalizes deviations from the pretrained action field and achieves 42.12\% AC success, compared with 38.00\% for weight decay and 41.13\% for $L_2$-SP.
The gain over $L_2$-SP suggests that preserving the action field can be more effective than preserving weights.

\noindent
\begin{minipage}{\linewidth}
\captionof{table}{\textbf{LIBERO-PRO success rates (\%).} AC success is higher when selection considers Prior Drift (top) and when regularization targets the action field rather than weights (bottom).}\label{tab:additional}
\centering\small
\setlength{\tabcolsep}{3pt}
\begin{tabular*}{.87\linewidth}{@{\extracolsep{\fill}}lrrr@{}}
\toprule
Method & Original & AP & AC\\
\midrule
Validation loss (30k) & 91.00 & 84.13 & 32.63\\
Pareto drift control (25k) & \textbf{95.50} & \textbf{89.00} & \textbf{35.88}\\
\midrule
Weight decay & 95.75 & 90.75 & 38.00\\
$L_2$-SP & 96.50 & 90.50 & 41.13\\
BAFR (ours) & \textbf{98.00} & \textbf{91.50} & \textbf{42.12}\\
\bottomrule
\end{tabular*}
\end{minipage}
\par

%% file: supple.tex
\setcounter{section}{0}\setcounter{table}{0}\setcounter{figure}{0}\setcounter{equation}{0}
\renewcommand{\theHsection}{sup.\arabic{section}}
\renewcommand{\theHtable}{sup.\arabic{table}}
\renewcommand{\theHfigure}{sup.\arabic{figure}}
\renewcommand{\theHequation}{sup.\arabic{section}.\arabic{equation}}
\renewcommand{\thesection}{S\arabic{section}}
\renewcommand{\thetable}{S\arabic{table}}
\renewcommand{\thefigure}{S\arabic{figure}}
\renewcommand{\theequation}{S\arabic{equation}}

\begin{center}{\Large\bfseries Supplementary Material}\end{center}

\paragraph{Overview}
This supplementary material is organized as follows.
\Sref{sec:supp_implementation} provides the diagnostic protocol, score normalization, and training details used for Pareto drift control and \bafr{}.
\Sref{sec:supp_protocol} reports the final suite-wise LIBERO-PRO success rates.
\Sref{sec:supp_quantitative} analyzes how Target Error and Prior Drift change with iteration and batch size and how those trends align with action-preserving (AP) and action-changing (AC) success.
\Sref{sec:supp_baseline_backbone} gives RETAIN and OpenVLA-OFT backbone details.
\Sref{sec:supp_droid} provides an offline DROID diagnostic on real-world demonstration data.
\Sref{sec:supp_broader_memorization} reports the Cosmos-Policy evaluation and qualitative evidence motivating the broader BC fine-tuning drift concern.

\section{Implementation Details}
\label{sec:supp_implementation}
\subsection{Diagnostic Protocol}
\label{sec:supp_diagnostic_protocol}

\paragraph{Diagnostic batch construction}
As described in the main paper, $\mathcal{B}_{\mathrm{diag}}$ contains 8 training examples for each of the 40 LIBERO tasks, for a total of 320 examples. For each task, we keep the official ordering of the training examples, divide the examples into 8 consecutive groups, and sample one example uniformly from each group using \texttt{seed=42}. This sampling avoids concentrating the diagnostic batch on a small subset of demonstrations while keeping the batch size fixed across tasks.

\paragraph{Pareto drift control}
We run BC fine-tuning for 30k steps at each global batch size $B\in\{32,64,128,256\}$ (120k optimizer steps in total). Saving six checkpoints per run at $s\in\{5,10,15,20,25,30\}$k gives 24 candidates in $\mathcal{A}$. Before rollout evaluation, we normalize Target Error $T(\theta)$ and Prior Drift $D(\theta)$ over $\mathcal{A}$ and select the checkpoint closest to the origin in the normalized plane:
\begin{equation}
\theta^* =
\arg\min_{\theta_i\in\mathcal{A}}
\sqrt{\widehat{T}(\theta_i)^2+\widehat{D}(\theta_i)^2}.
\end{equation}
For $\pi_{0.5}$, all five task-balanced diagnostic batches (sampling seeds 42--46) select the same checkpoint ($B=64$, 25k steps; Table~\ref{tab:supp_pi05_setup}). We use rollout success rates only for evaluation after selection.

We use min-max normalization within the candidate set:
\begin{equation}
\resizebox{0.94\linewidth}{!}{$
\begin{aligned}
\widehat{T}(\theta)
&=
\frac{T(\theta)-\min_{\theta_j\in\mathcal{A}}T(\theta_j)}
{\max_{\theta_j\in\mathcal{A}}T(\theta_j)-\min_{\theta_j\in\mathcal{A}}T(\theta_j)},
&
\widehat{D}(\theta)
&=
\frac{D(\theta)-\min_{\theta_j\in\mathcal{A}}D(\theta_j)}
{\max_{\theta_j\in\mathcal{A}}D(\theta_j)-\min_{\theta_j\in\mathcal{A}}D(\theta_j)}.
\end{aligned}
$}
\end{equation}

\subsection{Training Details}
\label{sec:supp_training}
We use 1,693 LIBERO demonstrations across 40 tasks (29--50 per task).

\begin{center}
\captionsetup{type=table}
\scriptsize
\setlength{\tabcolsep}{1.8pt}
\renewcommand{\arraystretch}{1.04}
\captionof{table}{\textbf{$\pi_{0.5}$ fine-tuning hyperparameters on LIBERO.} Pareto drift control changes the batch size and selected training steps, while Base Action-Field Regularization adds \mbox{the action-field regularization term.}}
\label{tab:supp_pi05_setup}
\begin{tabularx}{\linewidth}{p{0.22\linewidth}YYY}
\toprule
Hyperparameter & Official FT & + Pareto drift control & + Base Action-Field Reg. \\
\midrule
Base policy & \multicolumn{3}{c}{Official $\pi_{0.5}$ base checkpoint} \\
Training data & \multicolumn{3}{c}{LIBERO demonstrations} \\
Trainable params & \multicolumn{3}{c}{All parameters} \\
\midrule
Global batch size & 256 & 64 & 64 \\
Training steps & 30,000 & 25,000 & 25,000 \\
Optimizer & \multicolumn{3}{c}{AdamW} \\
Warmup steps & 10,000 & 10,000 & 10,000 \\
Learning rate & $5.0{\times}10^{-5}$ & $5.0{\times}10^{-5}$ & $5.0{\times}10^{-5}$ \\
\midrule
Training objective & $\lossbc$ & $\lossbc$ & $\lossbc+\lambda_{\mathrm{act}}\lossreg$ \\
$\lambda_{\mathrm{act}}$ & 0 & 0 & $7.0{\times}10^{-4}$ \\
Reference for $\lossreg$ & -- & -- & Frozen base policy $\theta_0$ \\
\bottomrule
\end{tabularx}
\end{center}
\newpage

\paragraph{Base Action-Field Regularization}
We train the regularized policy separately with the same batch size and checkpoint step as the Pareto-selected policy ($B=64$, 25k steps; Table~\ref{tab:supp_pi05_setup}). The frozen base policy $\theta_0$ provides a reference for the pretrained action prior, not expert action labels.

\paragraph{Regularization-coefficient selection}
We choose $\lambda_{\mathrm{act}}$ before perturbation rollout evaluation using the same normalized Target Error--Prior Drift distance as Pareto drift control. A local diagnostic sweep compares the BC-only point with $\lambda_{\mathrm{act}}\in\{6,7,8\}{\times}10^{-4}$ on the fixed diagnostic batch. Under global normalization, the distances to the origin are 0.8191, 0.8059, 0.8047, and 0.8054, respectively. Thus, $\lambda_{\mathrm{act}}=7{\times}10^{-4}$ has the smallest distance in this local sweep; we use it for the final 25k checkpoint. Figure~\ref{fig:supp_lambda_act_selection} rescales each axis using only these four points. In a separate rollout comparison over $\lambda_{\mathrm{act}}\in\{3,5,6,7,8\}\times10^{-4}$, we obtain AP/AC success rates of 92.00\%/41.30\%, 92.75\%/39.28\%, 89.25\%/41.87\%, 91.50\%/42.12\%, and 90.88\%/38.99\%, respectively.

\begin{center}
\captionsetup{type=figure}
\includegraphics[width=0.66\linewidth]{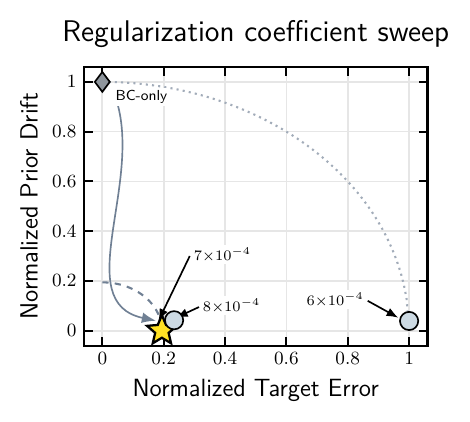}
\captionof{figure}{\textbf{Regularization-coefficient selection on the normalized Target Error--Prior Drift plane.}
We apply the min--max normalization from Section~\ref{sec:supp_diagnostic_protocol} within the coefficient-selection sweep, including the BC-only point and three Base Action-Field Regularization coefficients.
The BC-only point remains far from the origin because of high Prior Drift. The grey circles show the unselected $6{\times}10^{-4}$ and $8{\times}10^{-4}$ coefficients, and the star marks $\lambda_{\mathrm{act}}=7{\times}10^{-4}$, the smallest-distance point in this local sweep.}
\label{fig:supp_lambda_act_selection}
\end{center}

\newpage
\section{Suite-Wise Success Rates}
\label{sec:supp_protocol}

Table~\ref{tab:supp_final_suite_breakdown} shows the full suite-wise success rates for the final $\pi_{0.5}$ and \bafr{} comparison. The all-suites rows summarize the aggregate result, and the suite-wise rows show the same pattern for the final method: AC Avg. and All Avg. improve in every LIBERO suite, while AP Avg. remains close to the $\pi_{0.5}$ baseline. Thus, the aggregate result is not driven by a single suite, and the main conclusion remains consistent suite-wise.

\begin{center}
\begin{minipage}{\linewidth}\centering
\captionsetup{type=table}
\scriptsize
\setlength{\tabcolsep}{3.5pt}
\captionof{table}{\textbf{Final rollout success rates (\%).} All-suites rows summarize the aggregate $\pi_{0.5}$ and \bafr{} comparison. Suite-wise rows decompose the final comparison by LIBERO suite.}
\label{tab:supp_final_suite_breakdown}
\resizebox{\linewidth}{!}{\begin{tabular}{llcccccccc}
\toprule
Scope & Method & Orig & Obj. & Lang. & AP Avg. & Swap & Task & AC Avg. & All Avg. \\
\midrule
All suites & $\pi_{0.5}$ & 93.25 & \textbf{86.25} & 96.75 & \textbf{91.50} & 27.00 & 25.25 & 26.12 & 65.70 \\
All suites & + Base Action-Field Reg. & \textbf{98.00} & 84.75 & \textbf{98.25} & \textbf{91.50} & \textbf{44.75} & \textbf{39.50} & \textbf{42.12} & \textbf{73.05} \\
\midrule
Spatial & $\pi_{0.5}$ & 95.00 & \textbf{100.00} & \textbf{98.00} & \textbf{99.00} & 51.00 & \textbf{54.00} & 52.50 & 79.60 \\
Spatial & + Base Action-Field Reg. & \textbf{99.00} & 98.00 & \textbf{98.00} & 98.00 & \textbf{63.00} & \textbf{54.00} & \textbf{58.50} & \textbf{82.40} \\
\midrule
Object suite & $\pi_{0.5}$ & \textbf{97.00} & \textbf{89.00} & \textbf{99.00} & \textbf{94.00} & 22.00 & 11.00 & 16.50 & 63.60 \\
Object suite & + Base Action-Field Reg. & \textbf{97.00} & 86.00 & \textbf{99.00} & 92.50 & \textbf{60.00} & \textbf{41.00} & \textbf{50.50} & \textbf{76.60} \\
\midrule
Goal & $\pi_{0.5}$ & 90.00 & \textbf{87.00} & 96.00 & 91.50 & 29.00 & 20.00 & 24.50 & 64.40 \\
Goal & + Base Action-Field Reg. & \textbf{98.00} & \textbf{87.00} & \textbf{99.00} & \textbf{93.00} & \textbf{36.00} & \textbf{36.00} & \textbf{36.00} & \textbf{71.20} \\
\midrule
LIBERO-10 & $\pi_{0.5}$ & 91.00 & \textbf{69.00} & 94.00 & 81.50 & 6.00 & 16.00 & 11.00 & 55.20 \\
LIBERO-10 & + Base Action-Field Reg. & \textbf{98.00} & 68.00 & \textbf{97.00} & \textbf{82.50} & \textbf{20.00} & \textbf{27.00} & \textbf{23.50} & \textbf{62.00} \\
\bottomrule
\end{tabular}}
\end{minipage}
\end{center}

\section{Pareto Drift-Control Analysis}
\label{sec:supp_quantitative}

Figure~\ref{fig:supp_grid_diagnostics} examines whether the diagnostic quantities used for Pareto drift control track rollout robustness trends as fine-tuning configurations change. The figure changes one training setting at a time: panels (a,b) sweep checkpoint iteration, 10k, 20k, and 30k, with $B=256$ and learning rate $5\times10^{-5}$ fixed; panels (c,d) compare $B=64$ and $B=256$ with the checkpoint fixed at 30k and the learning rate fixed at $5\times10^{-5}$. The diagnostic batch and rollout protocol are fixed across all points. Increasing iteration lowers Target Error and raises Prior Drift; the corresponding rollout trend increases AP success but decreases AC success. Increasing batch size shows a similar direction: stronger target fitting and larger Prior Drift are associated with higher AP success but weaker AC success at the larger batch size. These trends support using Target Error and Prior Drift as diagnostic quantities for controlling fine-tuning drift, because improving action-changing behavior requires balancing target fitting against excessive drift.

\begin{center}
\captionsetup{type=figure}
\begin{minipage}{\linewidth}\centering
\includegraphics[width=0.90\linewidth]{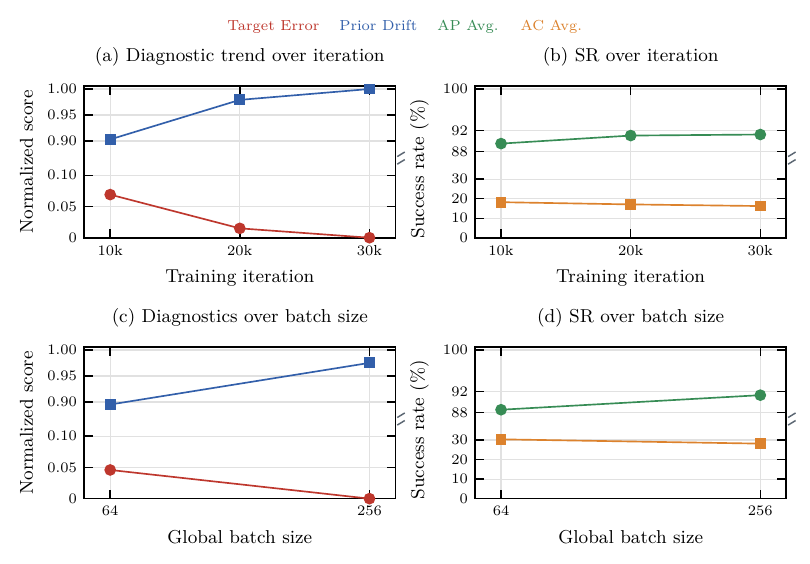}
\captionof{figure}{\textbf{Diagnostic quantities and AP/AC robustness trends.}
The color key maps red to Target Error, blue to Prior Drift, green to AP Avg., and orange to AC Avg. Panels (a,b) sweep checkpoint iteration with $B=256$ and learning rate $5\times10^{-5}$ fixed; panels (c,d) sweep global batch size with the checkpoint fixed at 30k and learning rate $5\times10^{-5}$ fixed. The y-axes use compact visual breaks over empty middle ranges, and tick labels report the original normalized scores or success rates. Panels (a,c) show normalized Target Error and Prior Drift, and panels (b,d) report rollout success rates. As iteration or batch size increases, Target Error tends to decrease and Prior Drift tends to increase; this diagnostic movement aligns with AP success increasing and AC success decreasing. These trends support using the two diagnostic quantities to control fine-tuning drift for improved action-changing robustness.}
\label{fig:supp_grid_diagnostics}
\end{minipage}
\end{center}

\section{Baseline and Backbone Details}
\label{sec:supp_baseline_backbone}

\paragraph{RETAIN sweep}
RETAIN~\citep{retain2026} forms a post-hoc parameter interpolation between the pretrained $\pi_{0.5}$ checkpoint and the LIBERO fine-tuned checkpoint, with larger $\alpha$ assigning more weight to the fine-tuned checkpoint. Table~\ref{tab:supp_retain_sweep} reports the interpolation range used for the main-paper baseline comparison. We omit $\alpha\leq0.4$ because these small-$\alpha$ settings strongly underfit the target LIBERO tasks, and include $\alpha=1.00$ as the official fine-tuned endpoint rather than an additional merged policy.

\begin{table}[H]
\centering
\scriptsize
\setlength{\tabcolsep}{3.5pt}
\caption{\textbf{RETAIN interpolation sweep on LIBERO-PRO perturbations.} All entries are success rates (\%).
The All column averages the four perturbation axes, excluding original LIBERO success.
AP Avg. and AC Avg. are computed from the object/language and swap/task columns, respectively. The $\alpha=1.00$ row is the official fine-tuned endpoint.}
\label{tab:supp_retain_sweep}
\resizebox{0.82\linewidth}{!}{\begin{tabular}{lccccccc}
\toprule
$\alpha$ & All & Swap & Obj. & Lang. & Task & AP Avg. & AC Avg. \\
\midrule
0.50 & 46.5 & 23.3 & 63.9 & 77.8 & 20.9 & 70.9 & 22.1 \\
0.60 & 51.3 & 26.2 & 70.7 & 86.5 & 21.8 & 78.6 & 24.0 \\
0.70 & 54.8 & 26.4 & 79.7 & 90.8 & 22.6 & 85.2 & 24.5 \\
0.80 & 57.4 & 28.9 & 83.1 & 94.1 & 23.5 & 88.6 & 26.2 \\
0.90 & 58.4 & \textbf{29.3} & 83.9 & 95.5 & 25.1 & 89.7 & \textbf{27.2} \\
1.00 (Official FT) & \textbf{58.8} & 27.0 & \textbf{86.3} & \textbf{96.8} & \textbf{25.3} & \textbf{91.5} & 26.1 \\
\bottomrule
\end{tabular}}
\end{table}

The sweep shows that RETAIN mainly recovers performance by moving toward the LIBERO fine-tuned checkpoint: object and language perturbations rise sharply with $\alpha$, and $\alpha=0.90$ is the best RETAIN point among the reported interpolations for AC Avg. The $\alpha=1.00$ endpoint confirms the same pattern: returning fully to the official fine-tuned policy preserves high AP Avg. but leaves AC Avg. close to the $\pi_{0.5}$ result in the main paper. Even the best RETAIN interpolation reaches only 27.2\% AC Avg., well below Pareto drift control (35.88\%) and \bafr{} (42.12\%). Thus, RETAIN is a useful post-hoc interpolation baseline, but it does not address action-changing drift as effectively as Pareto drift control and Base Action-Field Regularization.

\paragraph{OpenVLA-OFT}
For OpenVLA-OFT~\citep{kim2025fine}, we instantiate the same target fitting and prior preservation principle in the action-token output space of OpenVLA~\citep{kim2024openvla}.
Unlike $\pi_{0.5}$, OpenVLA-OFT does not define a flow-matching velocity field, so the prior term is not the velocity-space $\ell_2$ loss used by \bafr{}. The adapted OpenVLA-OFT model is initialized from \texttt{openvla/openvla-7b} and trained with the standard continuous $\ell_1$ OpenVLA-OFT action regression objective, while a frozen copy of the same base checkpoint provides the pretrained action-token distribution. Because the frozen base checkpoint does not contain the OFT continuous action head, we regularize the action-token distribution with the following KL term:
\begin{equation}
\mathcal{L}_{\mathrm{reg}}
=
\frac{1}{|\mathcal{M}_{\mathrm{act}}|}
\sum_{m\in\mathcal{M}_{\mathrm{act}}}
\mathrm{KL}\!\left(
p_{\theta_0}^{\mathrm{tok}}(\cdot \mid o,m)
\;\|\;
p_{\theta}^{\mathrm{tok}}(\cdot \mid o,m)
\right),
\end{equation}
where $\mathcal{M}_{\mathrm{act}}$ denotes action-token positions. Thus, only the model-specific output space for prior preservation changes: $\pi_{0.5}$ preserves a flow-matching action field, whereas OpenVLA-OFT preserves the pretrained OpenVLA action-token distribution. The target fitting loss remains unchanged, and the prior preservation term is replaced by the KL term available from the frozen base checkpoint.

\section{External DROID Action-Field Diagnostic}
\label{sec:supp_droid}

\begin{figure}[H]
\centering
\includegraphics[width=0.56\linewidth]{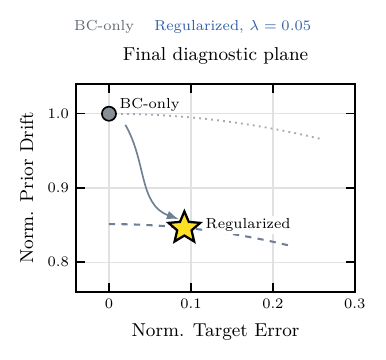}
\caption{\textbf{DROID offline final diagnostic plane.} The plane compares final BC-only and regularized checkpoints on a local DROID fine-tuning subset. Coordinates are min--max normalized using the $\pi_{0.5}$ base checkpoint, final BC-only checkpoint, and regularized method candidate; the base checkpoint is used only as a normalization reference.}
\label{fig:supp_droid_diagnostic}
\end{figure}

As an offline check beyond LIBERO, we apply the Target Error--Prior Drift diagnostic to a local DROID fine-tuning subset. This is not a DROID rollout or real-robot manipulation evaluation. We fine-tune from the $\pi_{0.5}$ base checkpoint on a local 30-episode DROID subset for 2,000 steps and compute diagnostics on a fixed DROID batch. Figure~\ref{fig:supp_droid_diagnostic} compares the final BC-only checkpoint with a regularized checkpoint; the regularized checkpoint uses $\lambda=0.05$ only for this DROID diagnostic.

The final diagnostic plane shows that the regularized checkpoint has lower normalized Prior Drift than BC-only, with a small increase in normalized Target Error. This suggests that the same diagnostic can be computed on real-world demonstration data, not only on LIBERO. We interpret this result as evidence of diagnostic applicability outside simulation.

\section{Broader BC Fine-Tuning Drift Evaluation}
\label{sec:supp_broader_memorization}

The main experiments isolate BC fine-tuning drift in VLA policies by measuring action-field changes and controlled LIBERO-PRO robustness. As an additional check, we evaluate Cosmos-Policy~\citep{kim2026cosmos} on the same LIBERO-PRO perturbation axes. Table~\ref{tab:supp_cosmos_policy} reports the success-rate matrix for \texttt{nvidia/Cosmos-Policy-LIBERO-Predict2-2B}, using all four base suites and the original, object, language, swap, and task settings.

\begin{table}[H]
\centering
\scriptsize
\setlength{\tabcolsep}{4pt}
\caption{\textbf{Cosmos-Policy LIBERO-PRO success rate (\%).} AP Avg. averages object and language perturbations, AC Avg. averages swap and task perturbations, and All Avg. column averages original success and all perturbation axes.}
\label{tab:supp_cosmos_policy}
\resizebox{\linewidth}{!}{\begin{tabular}{lcccccccc}
\toprule
Suite & Orig & Obj. & Lang. & AP Avg. & Swap & Task & AC Avg. & All Avg. \\
\midrule
Spatial & 97.0 & 97.0 & 95.0 & 96.0 & 4.0 & 68.0 & 36.0 & 72.2 \\
Object suite & 100.0 & 94.0 & 99.0 & 96.5 & 0.0 & 10.0 & 5.0 & 60.6 \\
Goal & 93.0 & 78.0 & 93.0 & 85.5 & 5.0 & 9.0 & 7.0 & 55.6 \\
LIBERO-10 & 99.0 & 60.0 & 94.0 & 77.0 & 0.0 & 10.0 & 5.0 & 52.6 \\
\midrule
Average & 97.2 & 82.2 & 95.2 & 88.8 & 2.2 & 24.2 & 13.2 & 60.2 \\
\bottomrule
\end{tabular}}
\end{table}

The pattern is consistent with the main paper's motivation: Cosmos-Policy keeps high original success and high action-preserving success, but drops sharply on action-changing perturbations, especially swap perturbations. This suggests that the BC fine-tuning drift concern is not limited to a single $\pi_{0.5}$ implementation detail.

The qualitative Cosmos-Policy visualizations illustrate a concrete version of this failure mode: under action-changing perturbations, the predicted action can remain directed toward the pre-perturbation target location, and the predicted future image can also preserve the original target object rather than the perturbed target.

\begin{figure}[H]
\centering
\includegraphics[width=1.0\linewidth]{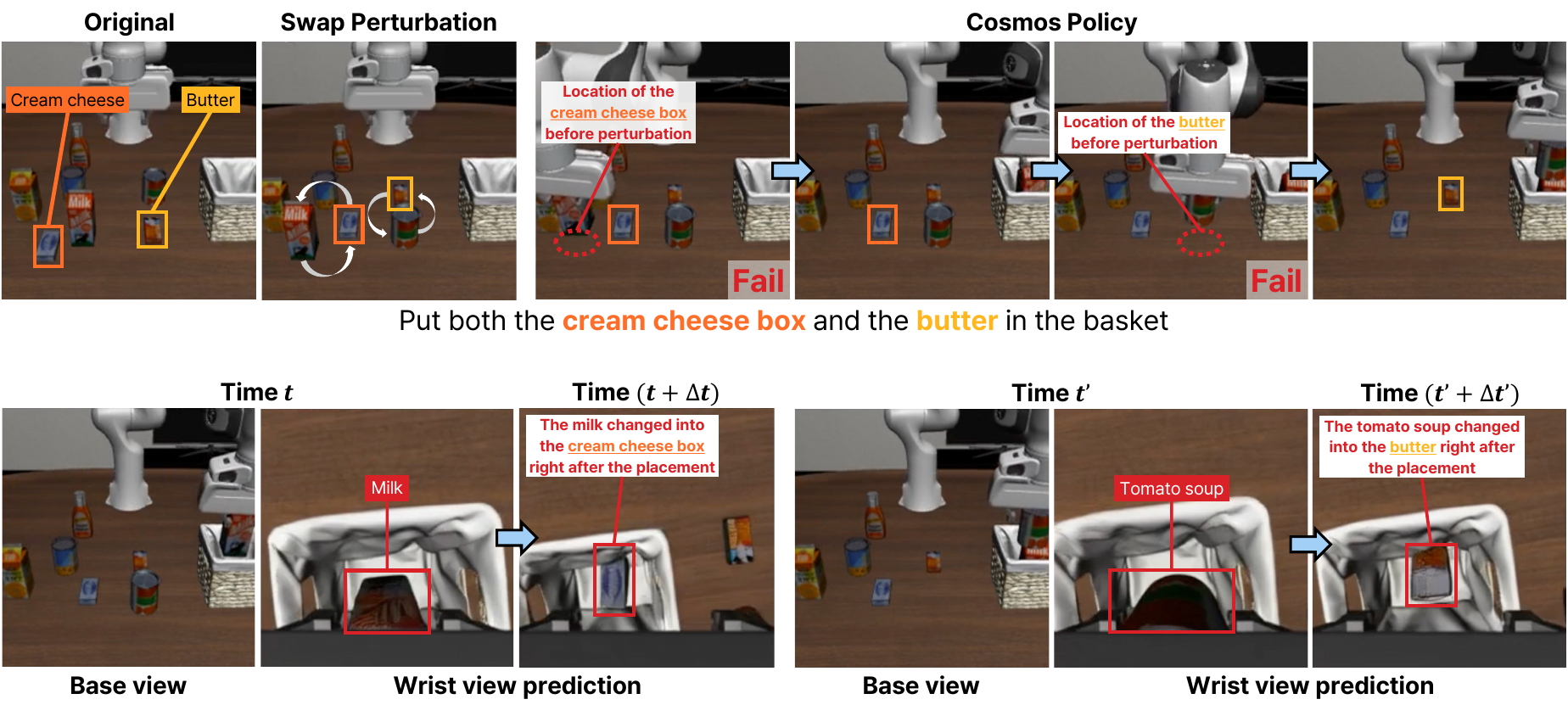}
\caption{\textbf{Qualitative Cosmos-Policy examples.} The top row shows the original scene, the swap perturbation, and the resulting Cosmos-Policy rollout. Given the same language instruction, the policy behaves as if the target objects remained at their pre-perturbation locations, causing failures after the cream cheese box and butter are swapped with distractor objects. The bottom row shows wrist-view predictions during execution: after the policy places milk and tomato soup, the predicted wrist views still depict the target objects that should have been placed, \ie, the cream cheese box at $t+\Delta t$ and the butter at $t' + \Delta t'$.}
\label{fig:supp_cosmos_policy_qualitative}
\end{figure}